\documentclass{article}

\PassOptionsToPackage{numbers, compress}{natbib}

\usepackage[main,final]{neurips_2026}

\usepackage[utf8]{inputenc} 
\usepackage[T1]{fontenc}    
\usepackage{hyperref}       
\hypersetup{hidelinks}
\usepackage{url}            
\usepackage{booktabs}       
\usepackage{amsfonts}       
\usepackage{nicefrac}       
\usepackage{microtype}      
\usepackage{xcolor}         
\usepackage{graphicx}       

\usepackage{algorithm}
\usepackage{algorithmic}
\usepackage{amsmath}
\usepackage{amssymb}
\usepackage{pifont}
\usepackage{makecell}
\usepackage{caption}
\newcommand{\cmark}{{\color{green!70!black}\ding{51}}}%
\newcommand{\xmark}{{\color{red!80!black}\ding{55}}}%
\usepackage{wrapfig}
\usepackage{capt-of}
\usepackage{graphicx}
\usepackage{subcaption}
\usepackage{multirow}
\title{FedReCall: Recalling Client-Specific Directions in Federated LoRA Fine-tuning}

\author{
  Chang Liu$^{1,2\dagger}$ \quad Jinqian Chen$^{1,2\dagger}$ \quad Xiangyang Yang$^{1}$ \quad Jihua Zhu$^{1,2}$\thanks{Corresponding author.} \\
  $^1$School of Software Engineering, Xi'an Jiaotong University, Xi'an, China\\
  $^2$State Key Laboratory of Human-Machine Hybrid Augmented Intelligence\\
  Xi'an Jiaotong University, Xi'an, China\\
  \texttt{chang.liu@stu.xjtu.edu.cn, zhujh@xjtu.edu.cn}
}

\begin{document}

\maketitle
\begingroup
  \renewcommand{\thefootnote}{\fnsymbol{footnote}}
  \footnotetext[2]{Equal contribution.}
\endgroup

\begin{abstract}
  Low-rank adaptation (LoRA) enables communication-efficient federated fine-tuning of large language models, but standard FedLoRA averages the factors $A$ and $B$ separately even though the model update is determined by their product $\Delta W=sBA$. Under task heterogeneity, directions that are locally useful but weakly shared across clients may be insufficiently retained in the aggregated update; we call this selective attenuation \emph{directional dilution}. 
  We analyze this effect through the singular directions of client LoRA updates and find that low-strength directions are most vulnerable to dilution. Their repeated owner-specific recovery suggests client-specific adaptation signals rather than random noise.
  We propose \textsc{FedReCall}, a client-private plug-in that captures observable dilution gaps, selects reliable diluted directions into a private frozen cache, and recalls them through a low-rank bypass guarded by a single-batch loss probe when the client next participates.
  As a plug-in, \textsc{FedReCall} can be seamlessly integrated into existing FedLoRA methods without changing their aggregation rules, communication payloads, or trainable-parameter sets, consistently improving personalized adaptation and improving global evaluation metrics on most aggregators.
\end{abstract}

\section{Introduction}
Large language models (LLMs) are increasingly adapted to specialized tasks, but full fine-tuning remains expensive at scale~\cite{touvron2023llama,han2024parameter}.
Low-rank adaptation (LoRA)~\cite{hu2022lora} offers a practical alternative by training a compact update $\Delta W=\frac{\alpha}{r}BA$ while keeping the backbone frozen.
When task data is distributed across privacy-sensitive clients, federated LoRA (FedLoRA) further reduces communication because clients exchange only lightweight adapter factors rather than full model weights~\cite{mcmahan2017communication,guo2025federated}.

\begin{wrapfigure}{r}{0.50\textwidth}
  \centering

  \begin{minipage}{0.98\linewidth}
    \centering
    \includegraphics[
      width=\linewidth,
      height=0.23\textheight,
      keepaspectratio]{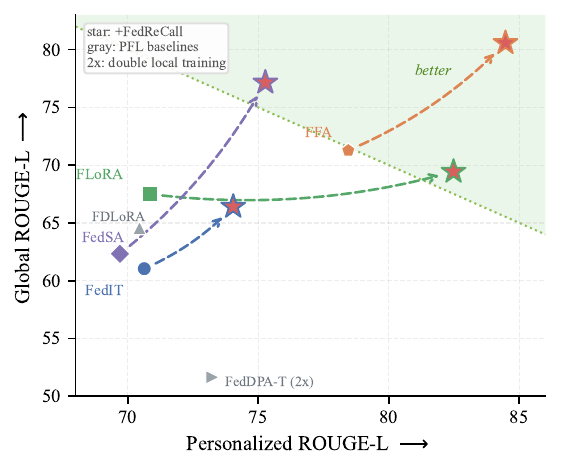}
    \captionsetup{type=figure,skip=3pt}
    \captionof{figure}{Performance balance between client-side and global performance.}
    \label{fig:intro-rougel}
    \par\addvspace{6pt}
    
    \captionsetup{justification=raggedright,singlelinecheck=false,position=top,skip=4pt}
    \captionof{table}{Comparison of FedLoRA methods.}
    \label{tab:intro-comparison}
    \footnotesize
    \setlength{\tabcolsep}{1.4pt}
    \renewcommand{\arraystretch}{1.08}
    \begin{tabular*}{\linewidth}{@{}l@{\extracolsep{\fill}}ccccc@{}}
        \toprule
        Method
        & \makecell{Extra-\\param\\free}
        & \makecell{Extra-\\optim\\free}
        & \makecell{Extra-\\comm\\free}
        & \makecell{Personal-\\ization}
        & Plug-in \\
        \midrule
        FedIT      & \cmark & \cmark & \cmark & \xmark & --     \\
        FFA-LoRA   & \cmark & \cmark & \cmark & \xmark & \xmark \\
        FedSA-LoRA & \cmark & \cmark & \cmark & \cmark & \xmark \\
        FLoRA      & \cmark & \cmark & \xmark & \xmark & \xmark \\
        \midrule
        FDLoRA     & \xmark & \xmark & \cmark & \cmark & \xmark \\
        FedDPA-T   & \xmark & \xmark & \cmark & \cmark & \xmark \\
        \midrule
        \textbf{FedReCall} & \cmark & \cmark & \cmark & \cmark & \cmark \\
        \bottomrule
      \end{tabular*}
      \par\vspace{-14pt}
  \end{minipage}
\end{wrapfigure}

Existing FedLoRA methods mainly improve how LoRA factors are aggregated or decide which components remain private~\cite{yang2025federated,sun2024improving,chen2024robust,wang2024flora,bai2024flexlora,koo2025towards,singhal-etal-2025-fedex}.
Personalized FL offers another route, but typical PFL designs introduce extra local modules, optimization stages, or personalization-specific structures~\cite{arivazhagan2019federated,pFedme,li2021ditto,shen-etal-2025-pfedgpt}.
These approaches improve different parts of the overhead--capability trade-off, as summarized in Table~\ref{tab:intro-comparison}, but they do not directly ask which directions aggregation actually erases.

Federated learning compresses multiple client objectives into a single shared update, so task heterogeneity naturally creates \emph{update conflict}: directions with broad cross-client support tend to dominate, while directions that are useful to one client but weakly shared are more likely to be suppressed.
Even exact averaging of effective updates need not fully retain each client's locally useful directions.
Under factor-wise aggregation, the server averages $A$ and $B$ separately,
whereas each client's effective update is $\Delta W=sBA$.
We examine how well the aggregated update retains the directions
in these local updates.
We call the resulting selective attenuation of locally useful directions \emph{directional dilution}.
Our key insight is that the directions most vulnerable to aggregation are not arbitrary noise, but recurring client-specific adaptation signals.
As shown in Figure~\ref{fig:motivation}, these directions suffer larger relative dilution, are repeatedly recovered by local training and suppressed again by aggregation, and correspond to the fragile client-specific components that standard sharing tends to smooth, distort, or cancel (Figure~\ref{fig:motivation}c).
Existing methods do not explicitly identify and locally restore this diluted directional signal.

We propose \emph{FedReCall} (\emph{Federated Re-injection of Client-Adaptive Lost directions}) to answer this question with a client-private recall mechanism.
After each aggregation, a participating client decomposes its effective LoRA update, measures how much the new global update retains along each local direction, and converts the missing positive strength into an observable dilution gap.
Reliable diluted directions are stored as a private frozen cache and recalled as a low-rank bypass when the client next participates; a single-batch quality gate enables the bypass only when it improves the client's local loss.
Each client keeps its cache locally and uploads the LoRA factors required by the base method,
whose server aggregation rule remains unchanged.

In our diagnostic, the relative dilution gap for tail and floor directions falls toward zero with FedReCall.
In the main experiment, all four base methods achieve higher personalized and global ROUGE-L with FedReCall (Figure~\ref{fig:intro-rougel}).
\paragraph{Contributions.}
\begin{itemize}
\item We uncover directional dilution, a structured form of personalization loss in which client-specific directions in local LoRA updates are insufficiently retained after aggregation.
\item We propose FedReCall, a client-private recall plug-in that restores diluted directions with an observable dilution gap, a frozen low-rank bypass, and a lightweight quality gate.
\item We show that FedReCall improves personalized and global performance across representative FedLoRA aggregators while preserving the original server rule, communication payload, and trainable-parameter set.
\end{itemize}

\section{Related Work}
\paragraph{Parameter-Efficient Fine-Tuning}
Parameter-efficient fine-tuning (PEFT) aims to adapt a large pre-trained model to downstream tasks while updating only a small subset of task-specific parameters and keeping the backbone largely frozen\cite{han2024parameter}.
A variety of PEFT techniques have been explored, including prompt-based tuning\cite{li2021prefix,lester2021power,khattak2023maple}, adapter-based methods\cite{houlsby2019parameter}, low-rank adaptation methods such as LoRA\cite{hu2022lora,liu2024dora,meng2024pissa}, and so on.
In this paper, we focus on LoRA, as it has become one of the most widely used PEFT methods for large models due to its strong adaptation performance, parameter efficiency, and broad applicability across downstream tasks\cite{hu2022lora,guo2025federated,dettmers2023qlora}.
While we adopt LoRA's parameterization, our focus is on client-specific
directions that are insufficiently retained after federated aggregation.

\paragraph{Parameter-Efficient Fine-Tuning in Federated Learning}
Recent work has introduced PEFT into federated learning to make the fine-tuning of pre-trained or foundation models feasible under limited client-side computation, memory, and communication budgets, since only a small subset of parameters needs to be optimized and exchanged\cite{sun2024exploring,chen2024robust}.
Existing studies have explored several PEFT mechanisms in federated settings, including prompt-based tuning\cite{lin2023efficient}, adapter-style modules\cite{yang2024dual,xiong2025pilot},
and LoRA-based fine-tuning\cite{chen2024robust,yi2023pfedlora,wang2024flora,bai2024flexlora}.
Among them, LoRA has become a particularly active direction in federated fine-tuning, with prior work addressing model heterogeneity and personalization\cite{yi2023pfedlora},
aggregation accuracy for heterogeneous LoRA adapters\cite{cho2024heterogeneous}, privacy-preserving and more stable LoRA optimization\cite{sun2024improving,jianhao2024promoting}, and robustness under increasing data heterogeneity\cite{koo2025towards,chen2024robust}.

\paragraph{Personalized Federated Learning}
Personalized federated learning (PFL) studies how to tailor federated models to individual clients under statistical heterogeneity.
Because client data distributions often differ substantially, a single global model may not perform equally well for every client\cite{arivazhagan2019federated,deng2020adaptive,pFedme,li2021ditto}.
Existing PFL methods address this issue in several ways.
Some split the model into globally shared and client-specific components, such as keeping a shared backbone with local personalization layers\cite{arivazhagan2019federated,pillutla2022federated} or learning a shared representation with client-specific heads\cite{collins2021exploiting,xu2023personalized}.
Others learn personalized models together with shared knowledge, for example by adaptively combining local and global models\cite{deng2020adaptive,hanzely2020federated}, or by learning personalized weighted combinations of available models\cite{FedFomo},
decoupling personalized optimization from global model learning in a bi-level formulation\cite{pFedme},
or improving fairness and robustness through personalization\cite{li2021ditto,lin2022personalized}.

\section{Method}
\subsection{Preliminaries and notations}\label{sec:preliminaries}

Consider a federated learning system with $N$ clients, each holding a private dataset $\mathcal{D}_c$.
All clients share a pre-trained backbone $W_{\mathrm{base}}$ and fine-tune it via LoRA~\cite{hu2022lora}: each LoRA-adapted layer $l$ adds a low-rank update $\Delta W_l = s_l B_l A_l$, where $B_l \in \mathbb{R}^{d_{\mathrm{out}} \times r}$, $A_l \in \mathbb{R}^{r \times d_{\mathrm{in}}}$, and $s_l = \alpha_l / r$ is the LoRA scaling factor.
In each communication round $t$, a subset $S_t \subseteq [N]$ of clients is selected.
Each selected client $c$ downloads the current global LoRA factors $(A_l^{t,\mathrm{glob}}, B_l^{t,\mathrm{glob}})$, performs local training, and uploads the trained factors $(A_{c,l}^t, B_{c,l}^t)$.

The server aggregates LoRA factors using the standard factor-wise FedIT protocol:
\begin{equation}\label{eq:factor-FedIT}
  A_l^{t+1,\mathrm{glob}} = \textstyle\sum_{j \in S_t} p_j A_{j,l}^t, \qquad
  B_l^{t+1,\mathrm{glob}} = \textstyle\sum_{j \in S_t} p_j B_{j,l}^t, \qquad
  \textstyle\sum_{j \in S_t} p_j = 1.
\end{equation}
This produces the actual global LoRA update used in the next round,
\begin{equation}
  \Delta W_l^{t+1,\mathrm{glob}} = s_l B_l^{t+1,\mathrm{glob}} A_l^{t+1,\mathrm{glob}} .
\end{equation}

Because the LoRA product is bilinear, factor-wise averaging does not preserve the effective update:
\begin{equation}\label{eq:aggregation-gap}
  s_l B_l^{t+1,\mathrm{glob}} A_l^{t+1,\mathrm{glob}}
  \neq
  \textstyle\sum_{j \in S_t} p_j \, s_l B_{j,l}^t A_{j,l}^t
\end{equation}
in general, meaning that averaging the factors separately need not reproduce
the average of the clients' effective updates. Appendix~\ref{app:aggregation-discrepancy} derives this algebraic
discrepancy and clarifies why exact effective-update averaging
need not preserve client-specific directions.

\paragraph{Direction decomposition.}
Each client's effective LoRA update admits a singular value decomposition
\begin{equation}\label{eq:local-svd}
  \Delta W_{c,l}^t = \textstyle\sum_{i=0}^{r-1} \sigma_i \, u_i v_i^\top,
\end{equation}
where $\sigma_0 \geq \cdots \geq \sigma_{r-1} \geq 0$ are the singular values (amplitudes) and $u_i \in \mathbb{R}^{d_{\mathrm{out}}}$, $v_i \in \mathbb{R}^{d_{\mathrm{in}}}$ are the corresponding singular vectors.
We call each rank-one atom $\phi_i = u_i v_i^\top$ a \emph{direction} in the update space; because $u_i$ and $v_i$ are columns of orthonormal bases, $\|\phi_i\|_F = 1$ and distinct atoms are Frobenius-orthogonal.
The Frobenius inner product $\langle M, \phi_i \rangle_F = u_i^\top M v_i$ measures how much of direction $\phi_i$ is present in any matrix $M$.
We group directions by index position $q_i = i/r$ into four bands: \emph{head} ($q < 0.2$), \emph{middle} ($0.2 \leq q < 0.6$), \emph{tail} ($0.6 \leq q < 0.9$), and \emph{floor} ($q \geq 0.9$).
The head band carries the largest-amplitude directions; the floor band carries the weakest non-trivial ones.

\subsection{Motivation: directional dilution under factor-wise aggregation}\label{sec:dilution}

Each direction $\phi_i$ in a client's update carries a portion of its adaptation signal, weighted by its amplitude $\sigma_i$.
Under factor-wise averaging, the resulting global update does not preserve
client directions equally. Our diagnostics show that low-strength
(tail/floor) directions exhibit larger relative local-to-global retention
gaps than high-strength (head) directions. These weak directions can contain
client-specific adaptation signals, as examined below.

To quantify this directional attenuation, we define two per-direction quantities.
The \emph{global retention} of direction $\phi_i$ is
\begin{equation}\label{eq:alpha}
  \alpha_i = \langle \Delta W_l^{t+1,\mathrm{glob}},\, \phi_i \rangle_F
  = s_l \, u_i^\top B_l^{t+1,\mathrm{glob}} (A_l^{t+1,\mathrm{glob}} v_i),
\end{equation}
and the \emph{dilution gap} is the local strength missing from this projection,
\begin{equation}\label{eq:delta}
  \delta_i = \max(0,\, \sigma_i - \alpha_i^+), \qquad \alpha_i^+ = \max(\alpha_i, 0).
\end{equation}
The relative gap $\delta_i / \sigma_i \in [0,1]$ (for $\sigma_i>0$) serves as a scale-invariant diagnostic; the absolute gap $\delta_i$ will be reused as the cache amplitude in Section~\ref{sec:fedrecall}.
We make two observations: \emph{which} directions are most affected (Obs.~1), and \emph{what role} they play (Obs.~2).
\begin{figure*}[t]
  \centering
  \captionsetup[subfigure]{
      skip=2pt,
      labelformat=parens,
      labelsep=none,
      justification=centering
  }

  \begin{subfigure}[b]{0.25\textwidth}
      \centering
      \includegraphics[
          width=\linewidth,
          trim=5 0 0 0,
          clip
      ]{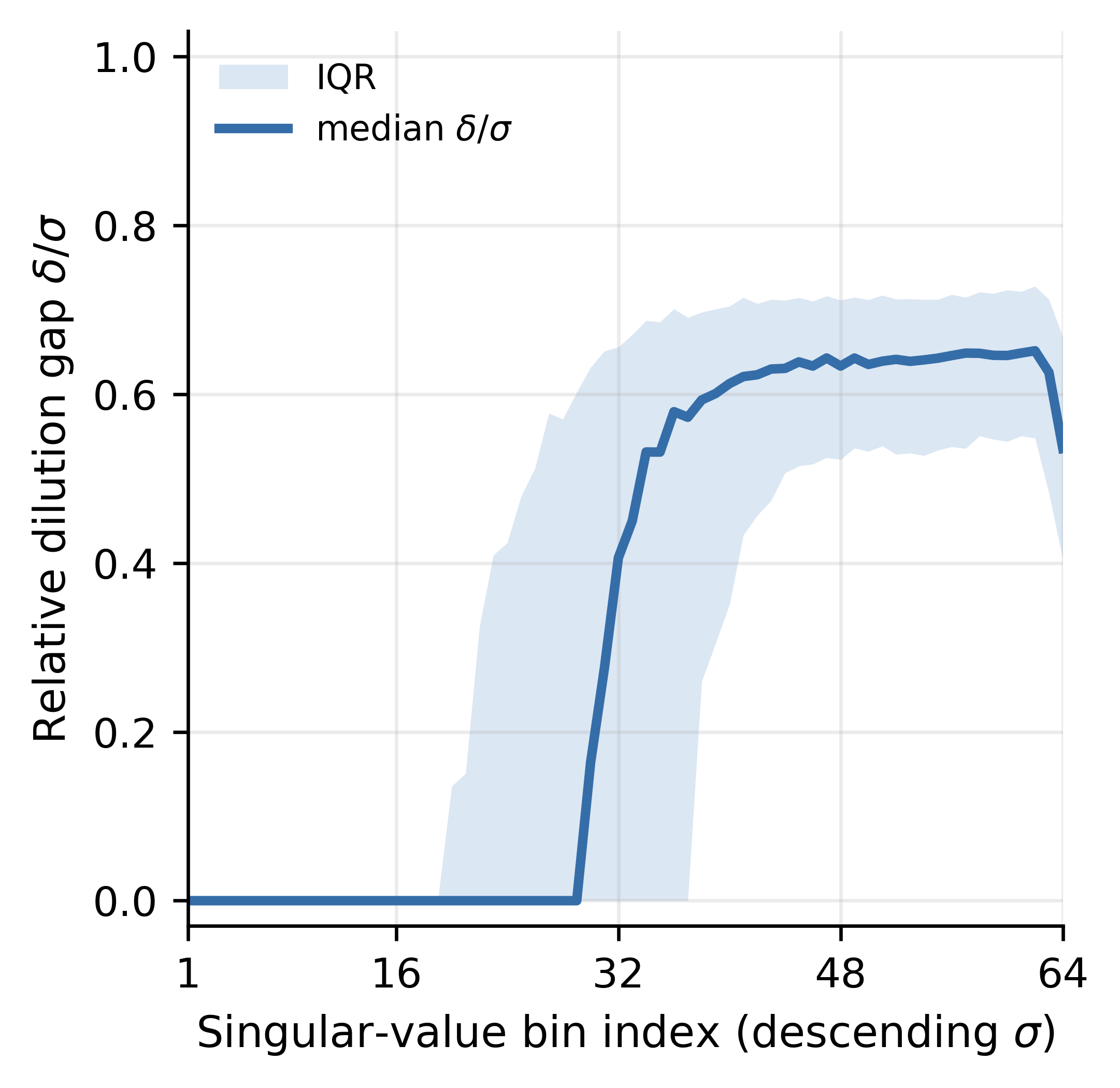}
      \caption{}
      \label{fig:motivation1}
  \end{subfigure}\hfill%
  \begin{subfigure}[b]{0.42\textwidth}
      \centering
      \includegraphics[
          width=\linewidth,
          trim=5 0 0 5,
          clip
      ]{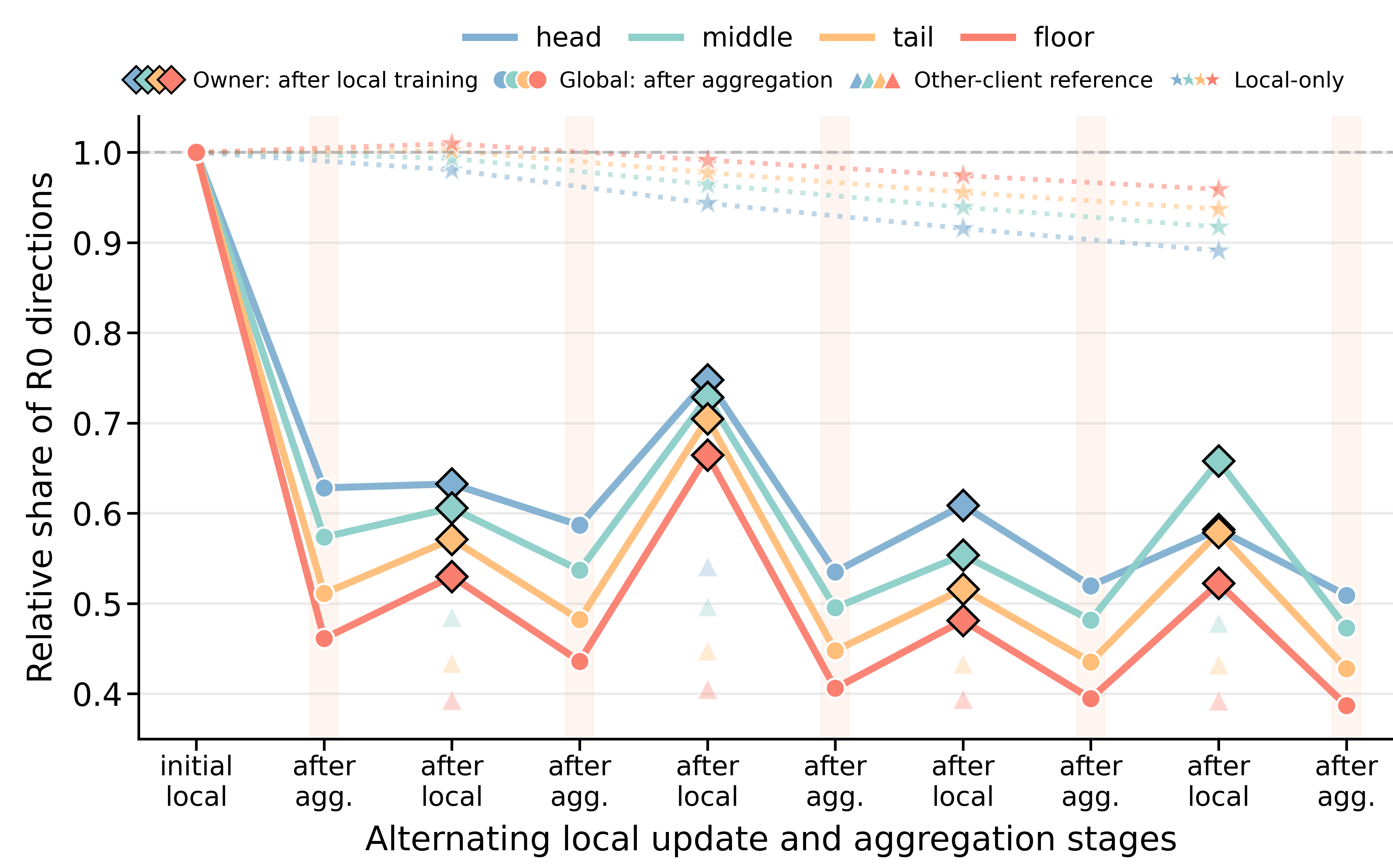}
      \caption{}
      \label{fig:motivation2}
  \end{subfigure}\hfill%
  \begin{subfigure}[b]{0.29\textwidth}
      \centering
      \includegraphics[
          width=\linewidth,
          trim=0 0 0 0,
          clip
      ]{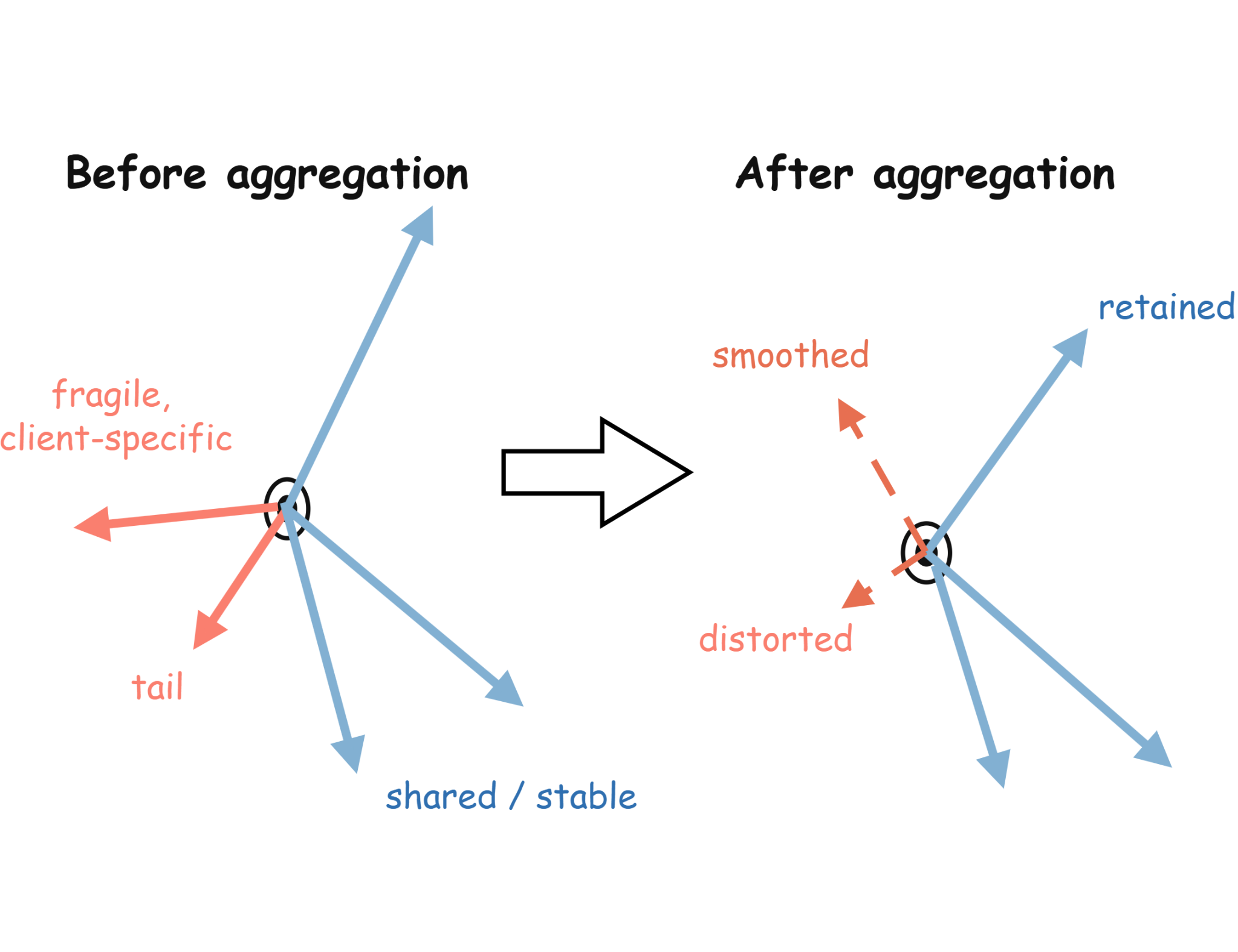}
      \caption{}
      \label{fig:motivation3}
  \end{subfigure}

  \caption{
      \textbf{Directional dilution in federated LoRA fine-tuning.}
      (a) Relative dilution gap across direction bands.
      (b) Recovery--disruption cycles across communication rounds.
      (c) Schematic illustration of directional dilution.
  }
  \label{fig:motivation}
\end{figure*}
\paragraph{Observation 1: Dilution is structured by within-client direction rank.}
Grouping directions by their rank position within each client's update, we observe that under factor-wise averaging,
the median relative local-to-global retention gap $\delta_i/\sigma_i$ increases monotonically
from head to floor (Figure~\ref{fig:motivation}).

\paragraph{Observation 2: The diluted directions encode client-specific adaptation knowledge.}
Three independent lines of evidence show that the directions most affected by aggregation carry functionally meaningful, client-owned signal.
\emph{(i) Persistence under local training.}
When aggregation is turned off (dashed lines in Figure~\ref{fig:motivation}), the band ordering \emph{reverses}: tail and floor directions are preserved best, while head and middle decay fastest.
The persistence of tail/floor directions under local training is consistent with their carrying useful local adaptation signal.
\emph{(ii) Owner specificity.}
Triangles in Figure~\ref{fig:motivation} show that a direction defined by client $c$ is recovered better by $c$ in subsequent rounds than by any other client, with the specificity gap largest in tail/floor.
These directions therefore encode adaptation signal that is client-specific rather than population-shared.
\emph{(iii) Direction-blind validation.}
Table~\ref{tab:gate} shows that the gate accepts 78\% of gap-weighted tail/floor cache injections on average, while rejecting all tested head/middle injections.
This direction-blind asymmetry supports the usefulness of tail/floor cache corrections.
Held-out frozen-model interventions further support useful, owner-specific information in the tested weak directions (Appendix~\ref{app:direction-controls}).

\paragraph{When weak directions contain client-specific signal.}
For a fixed layer and round, write the effective update as
\begin{equation}\label{eq:shared-private-model}
  X_c=S+P_c+E_c,\qquad \varepsilon_c=\|E_c\|_2,
\end{equation}
where $S$, $P_c$, and $E_c$ denote shared signal, structured
client-specific signal, and perturbations, respectively.

\textbf{Proposition 1.}
Assume that the singular vectors associated with nonzero singular
values of $S$ and $P_c$ are orthogonal across the two components
on both the left and the right. If
\begin{equation}\label{eq:private-signal-separation}
  \sigma_{\min}^{+}(S)>\sigma_{\max}(P_c)+2\varepsilon_c,
  \qquad
  \sigma_{\min}^{+}(P_c)>2\varepsilon_c,
\end{equation}
then Weyl's bound places the private-associated singular values of
$X_c$ between the shared and perturbation-only groups.
Here $\sigma_{\min}^{+}$ is the smallest nonzero singular value.

For normalized weights with $\sum_jp_jP_j=0$,
private signal cancels even under exact averaging:
\begingroup
\setlength{\belowdisplayskip}{2pt}
\setlength{\belowdisplayshortskip}{2pt}
\begin{equation}\label{eq:private-signal-cancellation}
  \bar X_{\mathrm{exact}}=\sum_jp_jX_j=S+\sum_jp_jE_j.
\end{equation}
\endgroup
Together, these observations show that client-specific adaptation signals
carried by tail/floor directions are not fully retained in the aggregated update.
The persistent zigzag in Figure~\ref{fig:motivation} further shows that this knowledge loss is not a one-time event: these directions are repeatedly recovered by local training and attenuated by subsequent aggregation, creating an avoidable recovery cost across participations.
We retain these diluted directions as private memory on their originating clients while preserving the server aggregation rule.
\subsection{FedReCall: client-private directional recall}\label{sec:fedrecall}
Guided by the dilution analysis above, FedReCall protects diluted tail/floor directions as client-private memory rather than as shared parameters.
It is a personalization plugin on top of standard factor-wise FedIT: clients still upload only clean LoRA factors, and the server aggregation rule is unchanged.
After each aggregation a participating client builds a correction cache (\textbf{cache construction}); when next selected, it loads the cache as a frozen bypass during local adaptation (\textbf{bypass injection}), gated against stale caches by a one-batch loss probe (\textbf{quality gate}).
\begin{figure}[t]
  \centering
  \includegraphics[width=1.0\linewidth]{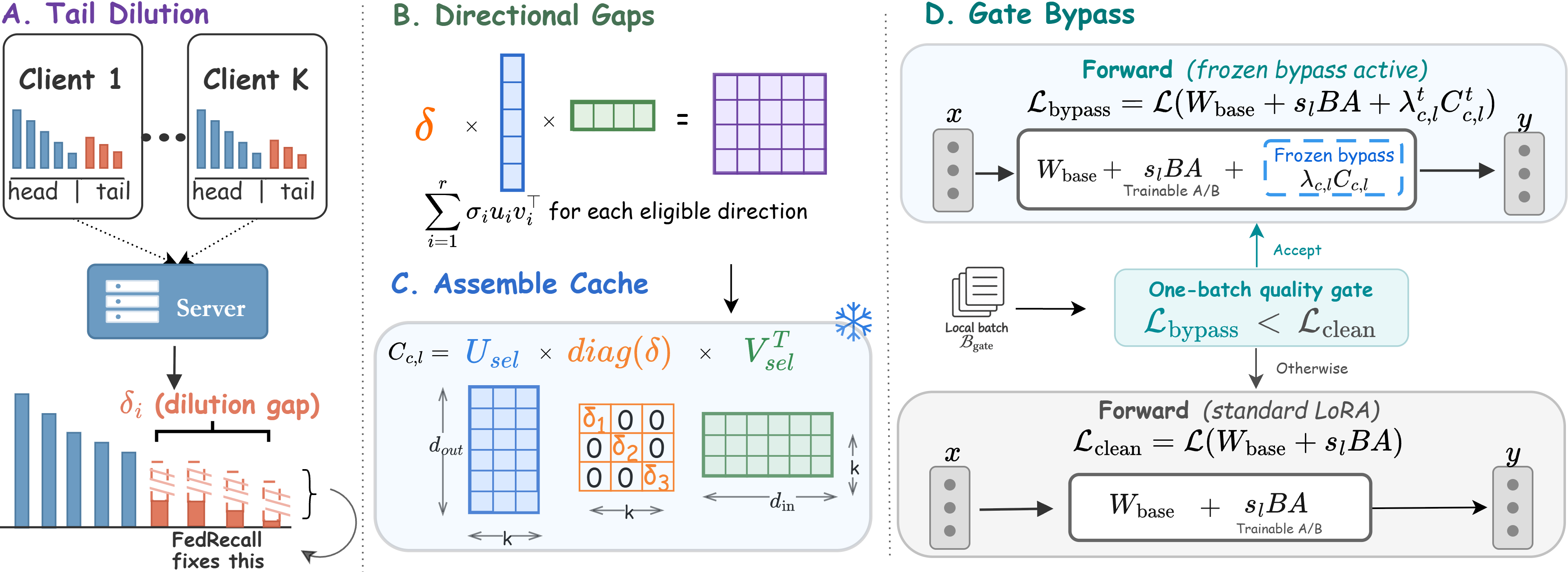}
  \caption{\textbf{Overview of FedReCall.}
  FedReCall targets observable dilution gaps in weak client-specific directions.
  After aggregation, each client estimates the missing directional strength, assembles the reliable gaps into a private frozen cache, and reuses the cache as a low-rank bypass in later local training.
  A one-batch gate enables the bypass only when it lowers the client's local loss; otherwise the client falls back to standard LoRA.}
  \label{fig:method}
\end{figure}

\paragraph{Cache construction.}
After client $c$ completes local training in round $t$ and receives the new post-aggregation global factors $(A_l^{t+1,\mathrm{glob}}, B_l^{t+1,\mathrm{glob}})$, it builds the correction cache in three steps.
First, the client decomposes its \emph{effective update} via SVD to obtain the singular triplets $\{(\sigma_i,u_i,v_i)\}_{i=0}^{n_{\mathrm{svd}}-1}$, where $n_{\mathrm{svd}}$ is the number of triplets returned before numerical filtering.
The same spectral bands defined in Section~\ref{sec:preliminaries} are applied using $q_i=i/n_{\mathrm{svd}}$. 
The effective update captures both the trained LoRA factors and any active bypass from the current round,
\begin{equation}\label{eq:effective-update}
  \widetilde{\Delta W}_{c,l}^{t}
  = s_l B_{c,l}^{t} A_{c,l}^{t}
  + m_c^t\, \lambda_{c,l}^{t}\, C_{c,l}^{\mathrm{prev}},
\end{equation}
where $m_c^t \in \{0,1\}$ indicates whether the bypass was enabled in round $t$ and $C_{c,l}^{\mathrm{prev}}$ is the cache from the client's most recent prior participation; for a first-time client, $m_c^t = 0$ and the effective update reduces to the trained LoRA factors alone.
Second, it computes the global retention $\alpha_i$ and dilution gap $\delta_i$ (Eqs.~\ref{eq:alpha}--\ref{eq:delta}) for each direction, using the Frobenius projection defined in Section~\ref{sec:dilution}; the value $\delta_i$ estimates how much client signal is missing from the current global model along direction $\phi_i$ and becomes the amplitude stored in the cache.
Third, motivated by the finding that tail/floor directions are both more strongly diluted and more client-specific (Section~\ref{sec:dilution}), it selects the eligible tail/floor set:
\begin{equation}\label{eq:eligibility}
  I_{c,l}^{t,\mathrm{elig}}
  =
  \bigl\{\, i \,:\,
  \delta_i > 0,\;
  \sigma_i \geq \tau_l,\;
  i \in \mathrm{tail} \cup \mathrm{floor}
  \,\bigr\},
\end{equation}
where $\tau_l = \epsilon_{\mathrm{rank}}\sigma_{l,\max}$ with $\epsilon_{\mathrm{rank}} = 10^{-4}$ excludes near-zero directions, and the index $i$ is restricted to the tail and floor bands defined in Section~\ref{sec:preliminaries}.
The private correction cache for layer $l$ is
\begin{equation}\label{eq:cache}
  C_{c,l}^{t}
  =
  \textstyle\sum_{i \in I_{c,l}^{t,\mathrm{elig}}}
  \delta_i\, u_i v_i^\top .
\end{equation}
The cache stores the selected singular triplets, and SVD is computed
via QR-compressed low-rank algebra (Appendix~\ref{app:qr-svd}).

\begin{wrapfigure}{r}{0.50\textwidth}
  \begin{minipage}{\linewidth}
    \setlength{\intextsep}{0pt}
    \begin{algorithm}[H]
      \captionsetup{font=small}
      \caption{FedReCall: client $c$, round $t$}
      \label{alg:fedrecall}
      \small
  \begin{algorithmic}[1]
  \REQUIRE $\eta > 0$
  \STATE \textbf{Input:} $\{A_l^t,B_l^t\}_l,\;\mathcal{D}_c$; optional $C_c^{\mathrm{prev}}$
  \STATE \textit{// Phase 1: Bypass injection}
  \IF{$C_c^{\mathrm{prev}}$ exists}
    \STATE $\lambda_{c,l}^{t} \leftarrow \eta \|s_l B_l^t A_l^t\|_F / (\|C_{c,l}^{\mathrm{prev}}\|_F+\epsilon)$
    \STATE $m_c^t \leftarrow \mathbf{1}[\mathcal{L}(\theta,\lambda^t C^{\mathrm{prev}};\mathcal{B}) < \mathcal{L}(\theta,\mathbf{0};\mathcal{B})]$
    \IF{$m_c^t=1$}
      \STATE $y \mathrel{+}= \lambda_{c,l}^{t} C_{c,l}^{\mathrm{prev}}x$ {\scriptsize(frozen)}
    \ENDIF
  \ELSE
    \STATE $m_c^t \leftarrow 0$ {\scriptsize(bootstrap)}
  \ENDIF
  \STATE \textit{// Phase 2: Local training}
  \STATE $\{(A_{c,l}^t,B_{c,l}^t)\}_l \leftarrow \mathrm{SGD}(\{A_l^t,B_l^t\}_l;\mathcal{D}_c)$
  \STATE Upload $\{(A_{c,l}^t,B_{c,l}^t)\}_l$
  \STATE \textit{// Phase 3: Cache construction}
  \STATE Receive $\{A_l^{t+1}, B_l^{t+1}\}_l$; compute $\widetilde{\Delta W}_{c,l}^{t}$
  \STATE $\{(\sigma_i,u_i,v_i)\}_{i=0}^{n_{\mathrm{svd}}-1} \leftarrow \mathrm{QRSVD}(\widetilde{\Delta W}_{c,l}^{t})$
  \STATE $\alpha_i \leftarrow \langle \Delta W_l^{t+1,\mathrm{glob}},\phi_i\rangle_F$; $\delta_i \leftarrow \max(0,\sigma_i-\alpha_i^+)$
  \STATE Select $I_{c,l}^t$ using Eq.~\ref{eq:eligibility}.
  \STATE $C_{c,l}^t \leftarrow \sum_{i\in I_{c,l}^t}\delta_i u_i v_i^\top$; store locally
  \end{algorithmic}
    \end{algorithm}
    \vspace{3\baselineskip}
  \end{minipage}
\end{wrapfigure}
\paragraph{Bypass injection and calibration.}\label{method-bypass}
When client $c$ is next selected, it loads the cached correction and injects it as a frozen additive bypass in each layer's forward pass:
\begin{equation}\label{eq:bypass}
  y = W_{\mathrm{base}} x + s_l B_l A_l x + \lambda_{c,l} C_{c,l} x.
\end{equation}
During local training, only $A_l$ and $B_l$ are optimized; $C_{c,l}$ is frozen and excluded from the optimizer, and the gradient pathways to $A_l$ and $B_l$ are unchanged (Appendix~\ref{app:gradient-flow}).
The bypass exploits the low-rank structure of $C_{c,l}$:
\begin{equation}\label{eq:bypass-lowrank}
  C_{c,l} x = U_{\mathrm{sel}} \bigl[\mathrm{diag}(\boldsymbol{\delta}) (V_{\mathrm{sel}}^\top x)\bigr],
\end{equation}
where $U_{\mathrm{sel}}$ and $V_{\mathrm{sel}}$ stack the selected left and right singular vectors.
The fixed hyperparameter $\eta$ sets the target bypass-to-LoRA norm ratio at the start of each participation. Calibration uses the downloaded global LoRA factors and the stored cache, and the resulting $\lambda_{c,l}$ remains fixed during local training:
\begin{equation}\label{eq:eta}
  \lambda_{c,l} = \eta \cdot \frac{\|s_l B_l A_l\|_F}{\|C_{c,l}\|_F + \epsilon}.
\end{equation}
Because the selected direction atoms are Frobenius-orthonormal, $\|C_{c,l}\|_F = \|\boldsymbol{\delta}\|_2$, which can be computed without materializing the full correction matrix.
For nonzero LoRA updates and cache norms well above $\epsilon$, this calibration sets the initial bypass-to-LoRA norm ratio approximately to $\eta$ (derivation in Appendix~\ref{app:eta-derivation}).
A single global $\eta$  thus suffices without per-layer tuning ($\eta$ = 0 recovers standard federated LoRA).

\paragraph{One-batch quality gate.}\label{method-gate}
A client's cached correction may become stale if the global model has evolved substantially since the cache was built.
Before enabling the bypass, FedReCall evaluates a single local mini-batch $\mathcal{B}_{\mathrm{gate}}$ under both the model without bypass and the bypassed model:
\begin{equation}\label{eq:gate}
  m_c^t = \mathbf{1}\!\left[\mathcal{L}\bigl(\theta^{\mathrm{LoRA}},\, \Lambda_c\, \mathbf{C}_c;\, \mathcal{B}_{\mathrm{gate}}\bigr)
  < \mathcal{L}\bigl(\theta^{\mathrm{LoRA}},\, \mathbf{0};\, \mathcal{B}_{\mathrm{gate}}\bigr)\right],
\end{equation}
where $\theta^{\mathrm{LoRA}} = \{(A_l, B_l)\}_l$ denotes the shared LoRA factors, $\Lambda_c\, \mathbf{C}_c = \{\lambda_{c,l}\, C_{c,l}\}_l$ denotes the per-layer frozen bypass, and $\mathbf{0}$ indicates the bypass is disabled.
If the gate rejects the cache, the client trains with standard LoRA for that round.
The gate's overhead is a single forward pass per model variant.

The full per-round procedure is summarized in Algorithm~\ref{alg:fedrecall}; 
beyond standard federated LoRA, FedReCall adds only the client-side cache 
construction (Phase~3) and bypass injection (Phase~1), with the server aggregation unchanged and a single hyperparameter $\eta$.

\section{Experiments}\label{sec:experiments}

\begin{table}[t]
  \caption{Main performance on the task-heterogeneous federation. Sample standard deviations are included where available.}
  \label{tab:main}
  \centering
  \small
  \setlength{\tabcolsep}{3.4pt}
  \resizebox{\linewidth}{!}{%
  \begin{tabular}{lccccc}
    \toprule
    & \multicolumn{3}{c}{Personalized client model} & \multicolumn{2}{c}{Global model} \\
    \cmidrule(lr){2-4}\cmidrule(lr){5-6}
    Method
    & Avg Pers.\ Loss $\downarrow$
    & Worst Loss $\downarrow$
    & Pers.\ ROUGE-L $\uparrow$
    & Avg Loss $\downarrow$
    & ROUGE-L $\uparrow$ \\
    \midrule
    FedIT             & $1.225$\,{\footnotesize$\pm 0.041$} & $2.201$\,{\footnotesize$\pm 0.107$} & $70.63$\,{\footnotesize$\pm 2.31$} & $2.252$\,{\footnotesize$\pm 0.087$} & $61.04$\,{\footnotesize$\pm 3.59$} \\
    \quad + FedReCall & \textbf{1.035\,{\footnotesize$\pm$ 0.070}} & \textbf{2.130\,{\footnotesize$\pm$ 0.094}} & \textbf{74.04\,{\footnotesize$\pm$ 2.57}} & \textbf{2.029\,{\footnotesize$\pm$ 0.027}} & \textbf{66.41\,{\footnotesize$\pm$ 2.31}} \\
    \midrule
    FLoRA             & $1.273$\,{\footnotesize$\pm 0.063$} & $1.460$\,{\footnotesize$\pm 0.069$} & $70.85$\,{\footnotesize$\pm 2.84$} & $2.397$\,{\footnotesize$\pm 0.083$} & $67.50$\,{\footnotesize$\pm 3.49$} \\
    \quad + FedReCall & \textbf{1.146\,{\footnotesize$\pm$ 0.050}} & \textbf{1.406\,{\footnotesize$\pm$ 0.039}} & \textbf{82.48\,{\footnotesize$\pm$ 1.66}} & \textbf{1.807\,{\footnotesize$\pm$ 0.072}} & \textbf{69.44\,{\footnotesize$\pm$ 3.14}} \\
    \midrule
    FFA-LoRA          & $1.345$\,{\footnotesize$\pm 0.063$} & $1.960$\,{\footnotesize$\pm 0.099$} & $78.45$\,{\footnotesize$\pm 2.66$} & $1.985$\,{\footnotesize$\pm 0.049$} & $71.28$\,{\footnotesize$\pm 3.27$} \\
    \quad + FedReCall & \textbf{1.089\,{\footnotesize$\pm$ 0.068}} & \textbf{1.554\,{\footnotesize$\pm$ 0.119}} & \textbf{84.47\,{\footnotesize$\pm$ 2.10}} & \textbf{1.244\,{\footnotesize$\pm$ 0.110}} & \textbf{80.58\,{\footnotesize$\pm$ 1.53}} \\
    \midrule
    FedSA-LoRA        & $1.291$\,{\footnotesize$\pm 0.037$} & $2.168$\,{\footnotesize$\pm 0.071$} & $69.70$\,{\footnotesize$\pm 1.34$} & $2.045$\,{\footnotesize$\pm 0.065$} & $62.33$\,{\footnotesize$\pm 2.49$} \\
    \quad + FedReCall & \textbf{1.236\,{\footnotesize$\pm$ 0.017}} & \textbf{2.164\,{\footnotesize$\pm$ 0.054}} & \textbf{75.27\,{\footnotesize$\pm$ 1.12}} & \textbf{1.414\,{\footnotesize$\pm$ 0.060}} & \textbf{77.16\,{\footnotesize$\pm$ 1.88}} \\
    \bottomrule
  \end{tabular}
  }
\end{table}

\subsection{Experimental setup}\label{sec:setup}

\begingroup
\setlength{\intextsep}{0pt}
\begin{wraptable}{r}{0.50\textwidth}
  \captionsetup{width=\linewidth,skip=2pt}
  \caption{Personalization and zero-shot generalization. Entries report loss $\downarrow$ / ROUGE-L $\uparrow$. Recall denotes FedReCall.}
  \label{tab:unseen-task-generalization}
  \centering
  \small
  \setlength{\tabcolsep}{2.5pt}
  \begin{tabular*}{\linewidth}{@{}l@{\extracolsep{\fill}}rr@{}}
    \toprule
    Method & Personalized & Zero-shot \\
    \midrule
    FedIT + Recall
      & \textbf{1.035} / 74.04 & 2.19 / 51.14 \\
    FFA-LoRA + Recall
      & 1.089 / \textbf{84.47} & \textbf{1.95} / \textbf{55.62} \\
    \midrule
    FedDPA-T (1$\times$)
      & 1.809 / 57.51 & 2.09 / 52.69 \\
    FedDPA-T (2$\times$)
      & 1.177 / 73.25 & 2.25 / 51.86 \\
    FDLoRA (1$\times$)
      & 1.326 / 70.45 & 2.42 / 50.41 \\
    \bottomrule
  \end{tabular*}
\end{wraptable}

Following~\citet{bai2024flexlora}, we construct a task-heterogeneous federated setting from the Super-Natural Instructions (SuperNI) dataset~\cite{wang2022super}.
The full pool contains 511 NLP tasks from 76 task types; each client holds a single task.
We randomly draw 50 clients (seed 42) as the training federation; details of the client selection are provided in Appendix~\ref{app:data}.
This federation is intentionally heterogeneous: each client corresponds to a distinct SuperNI task, the selected 50-client cohort spans 23 task types, and client data volumes are highly uneven.
The base model is DataJuicer-LLaMA-1.3B~\cite{touvron2023llama,chen2024data}, fine-tuned with LoRA~\cite{hu2022lora} ($r{=}32$); all methods share the same rank for fair comparison.
Unless otherwise stated, all reported numbers are averaged over three training seeds.
We compare against two families of baselines.
\emph{(i)~Aggregation-side methods}---FedIT~\cite{zhang2024FedIT}, FLoRA~\cite{wang2024flora}, FFA-LoRA~\cite{sun2024improving}, and FedSA-LoRA~\cite{guo2025selective}---differ in how they aggregate LoRA factors; FedReCall is layered on top of each as a plug-in (Table~\ref{tab:main}).
\emph{(ii)~Dual-LoRA personalization methods}---FedDPA-T~\cite{yang2024dual} and FDLoRA~\cite{qi2024fdlora}---each maintain a global and a local adapter; they provide comparisons of personalized performance and zero-shot generalization (Table~\ref{tab:unseen-task-generalization}).

\emph{Personalized} metrics (\emph{Avg Pers.\ Loss}, \emph{Avg Pers.\ ROUGE-L}) measure each client's post-local-adaptation performance.
\emph{Global} metrics (\emph{Avg Loss}, \emph{Avg ROUGE-L}) assess the global model before any local adaptation, tracking how the plug-in influences the shared model.

\subsection{Main results: FedReCall as a plug-in}\label{sec:main-results}

Table~\ref{tab:main} compares four aggregation-side baselines with and without FedReCall on the 50-client SuperNI-derived federation.
We report both client-side metrics after local adaptation and global-model metrics before any local adaptation.
FedReCall uses the same candidate grid for its bypass-strength parameter $\eta$ across all plug-in settings.
The full sweep is reported in Appendix~\ref{app:eta-sweep}; no per-client or per-layer $\eta$ tuning is used.

\paragraph{FedReCall consistently improves personalized adaptation as a plug-in.}
Table~\ref{tab:main} shows that adding FedReCall improves average personalized loss and personalized ROUGE-L for every aggregation-side baseline.
The improvement is not limited to the standard FedIT setting: it also appears when the base method changes which LoRA factors are shared, fixed, or aggregated.
FedSA-LoRA, for example, keeps $B$ local, which can reduce the exposure of $B$-side client-specific information to direct averaging.
However, this is a factor-level design choice, whereas FedReCall identifies and recalls diluted directions in the effective update $\Delta W=BA$.
The strongest gains occur for FFA-LoRA and FLoRA, while FedSA-LoRA shows a smaller but still positive personalized improvement.
This pattern is consistent with the view that FedReCall is most useful when the base aggregator leaves an observable directional gap to repair; Section~\ref{sec:ablation} examines this interpretation through the $\eta$ sensitivity and fragility diagnostics.
In the same-round paired analysis, FedReCall lowers average loss in multiple client groups (Appendix~C).

\paragraph{FedReCall improves global model quality alongside personalization.}
FedReCall improves global model quality across all four aggregators
while preserving the base aggregation rule.
We interpret these gains as a benefit of retaining recurring
client-specific corrections locally, allowing the uploaded clean
LoRA factors to devote more capacity to shared adaptation.
FFA-LoRA shows the largest relative reduction in global loss after adding FedReCall ($37\%$), alongside a $9.3$-point increase in global ROUGE-L.
These paired gains show that client-private recall can improve both personalized adaptation and global-model quality.
FedReCall introduces additional client-side computation for cache construction and gate evaluation; detailed wall-clock measurements are reported in Appendix~\ref{app:infra}.
\par
\endgroup
\setlength{\intextsep}{3pt}
\begin{wraptable}{r}{0.50\textwidth}
  \centering
  \captionsetup{width=\linewidth,skip=0.5pt}
  \caption{FedReCall component ablation.}
  \label{tab:ablation-components}
  \small
  \setlength{\tabcolsep}{3pt}
  \begin{tabular*}{\linewidth}{@{}cc@{\extracolsep{\fill}}ccc@{}}
    \toprule
    Bypass & Gate
    & \shortstack{Avg. Pers.\\loss $\downarrow$}
    & \shortstack{Global\\loss $\downarrow$}
    & $\Delta$ vs.\ FedIT \\
    \midrule
    --         & --         & 1.225          & 2.252 & -- \\
    \checkmark & --         & 1.115          & 2.329 & $-9.0\%$ \\
    \checkmark & \checkmark & \textbf{1.035} & \textbf{2.029} & \textbf{$-15.5\%$} \\
    \bottomrule
  \end{tabular*}
\end{wraptable}
\paragraph{Personalization and zero-shot generalization.}
Table~\ref{tab:unseen-task-generalization} compares two FedReCall configurations with dual-adapter personalization methods.
Both configurations outperform the dual-adapter baselines on personalized loss and ROUGE-L, including FedDPA-T with twice the local-training budget.
FFA-LoRA + FedReCall also achieves the best zero-shot loss and ROUGE-L in this comparison.
Zero-shot metrics evaluate the final shared model on unseen task types without local adaptation or private recall.
These results support a favorable balance between personalization and shared-model generalization without a second trainable adapter.
\subsection{Ablation and analysis}\label{sec:ablation}\label{sec:mechanism}
\begin{figure}[!b]
  \centering
  \includegraphics[width=\linewidth]{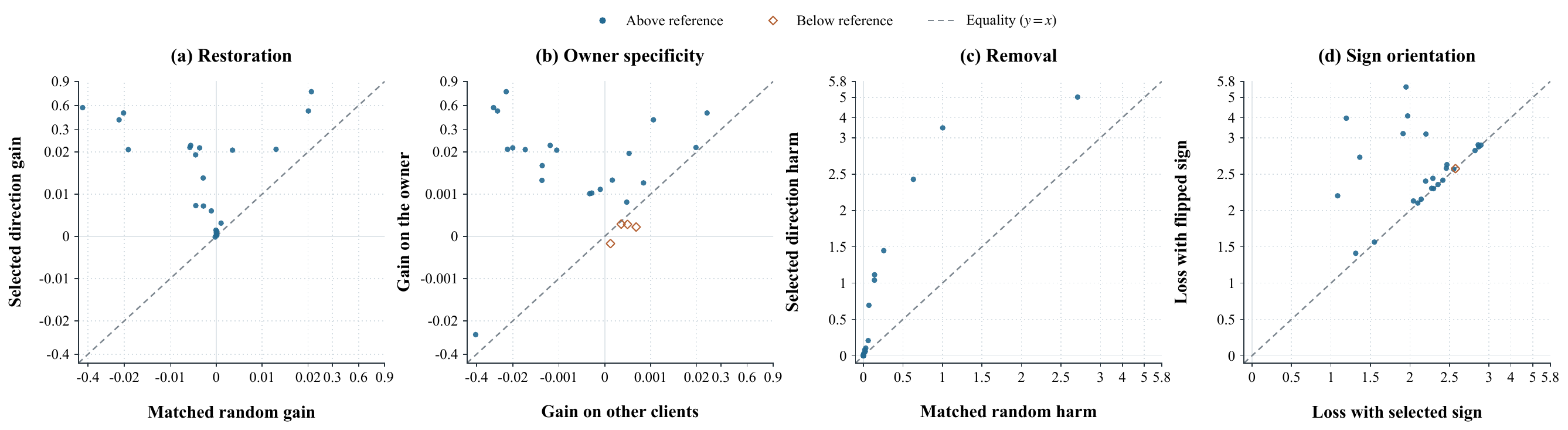}
  \caption{\textbf{Restoring, removing, and reversing selected directions.}
  Each point represents one client.}
  \label{fig:direction-interventions}
\end{figure}

\suppressfloats[t]
\begin{figure}[t]
  \centering
  \includegraphics[width=0.72\linewidth]{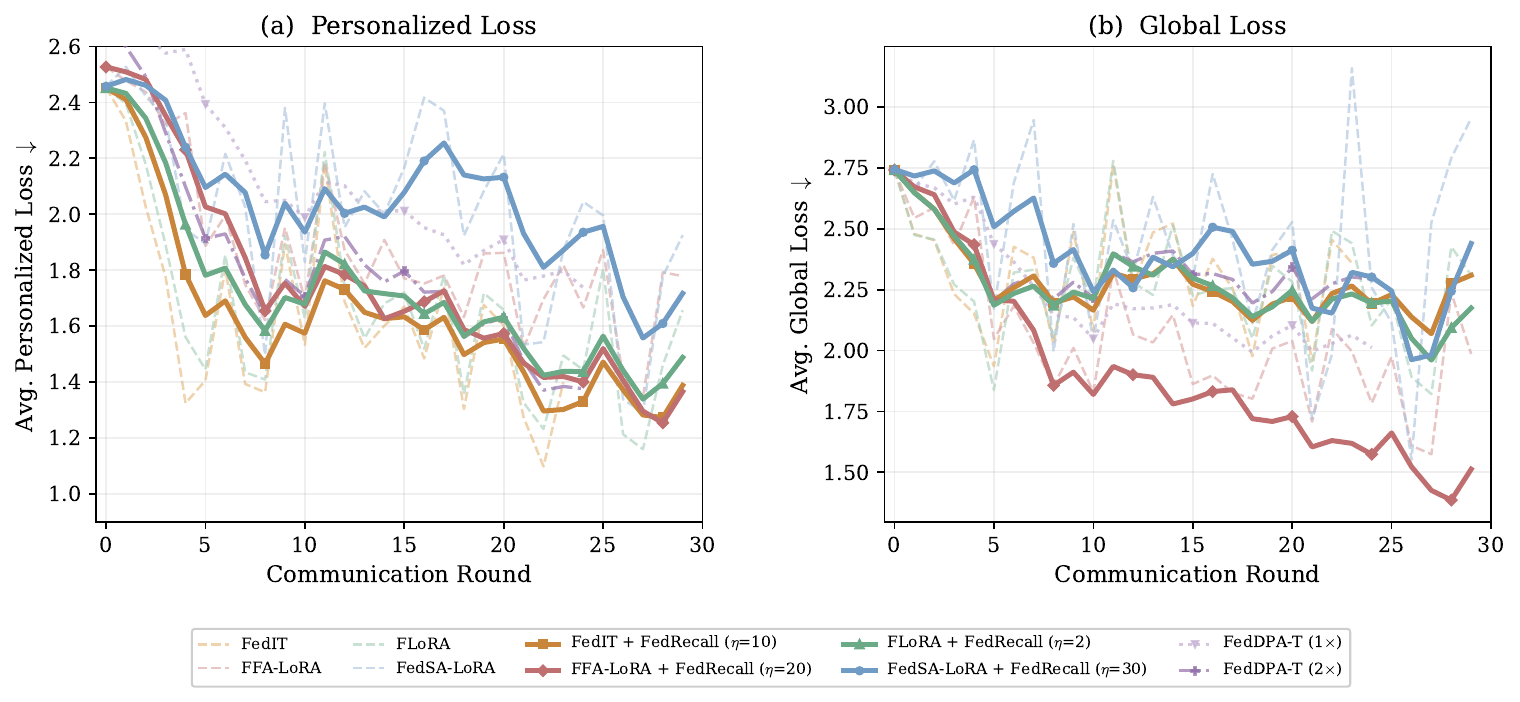}
  \caption{\textbf{Training dynamics with and without FedReCall.}
  Dashed curves are base aggregators; solid curves add FedReCall, with EMA smoothing used only for visualization.}
  \label{fig:convergence}
\end{figure}

We examine how FedReCall’s design choices contribute to directional repair and personalized performance.
The ablations follow the mechanism in Section~\ref{sec:dilution}: a useful correction should restore diluted directions locally, reject stale private signal, and operate on the effective update $\Delta W$ where dilution is defined.

\begin{wraptable}{R}{0.48\textwidth}
  \centering
  \captionsetup{width=\linewidth}
  \caption{Recall-operand ablation on FFA-LoRA.}\label{tab:ffa}
  \small
  \setlength{\tabcolsep}{3pt}
  \begin{tabular*}{\linewidth}{@{\extracolsep{\fill}}lrr@{}}
    \toprule
    Recall operand & Avg. Pers. Loss $\downarrow$ & ROUGE-L $\uparrow$ \\
    \midrule
    None & 1.345 & 78.45 \\
    $B$ & 1.344 & 77.83 \\
    $BA$ & \textbf{1.089} & \textbf{84.47} \\
    \bottomrule
  \end{tabular*}
\end{wraptable}

\paragraph{Direction-specific functional value.}
Figure~\ref{fig:direction-interventions} examines whether the selected weak directions contain useful, client-specific information.
We test their effects through restoration, removal, and sign reversal, without gate selection or retraining.
Restoration generally yields greater gains for selected than random directions (a), 
and for owners than other clients on average (b).
Removing selected directions is more harmful than removing random directions (c),
while sign reversal generally increases loss relative to the original correction (d).
Appendix~\ref{app:direction-controls} reports practical evaluations of the complete bypass.

\paragraph{Recall operand.}
Table~\ref{tab:ffa} compares recall constructed from an individual factor with recall constructed from the effective update.
The naive $B$-only variant provides no benefit, whereas $BA$-based recall improves both loss and ROUGE-L.
This supports measuring directional gaps in the effective update rather than directly in a single factor.
\begin{figure}[t]
  \centering

  \begin{minipage}[t]{0.37\linewidth}
    \centering
    \includegraphics[width=\linewidth]{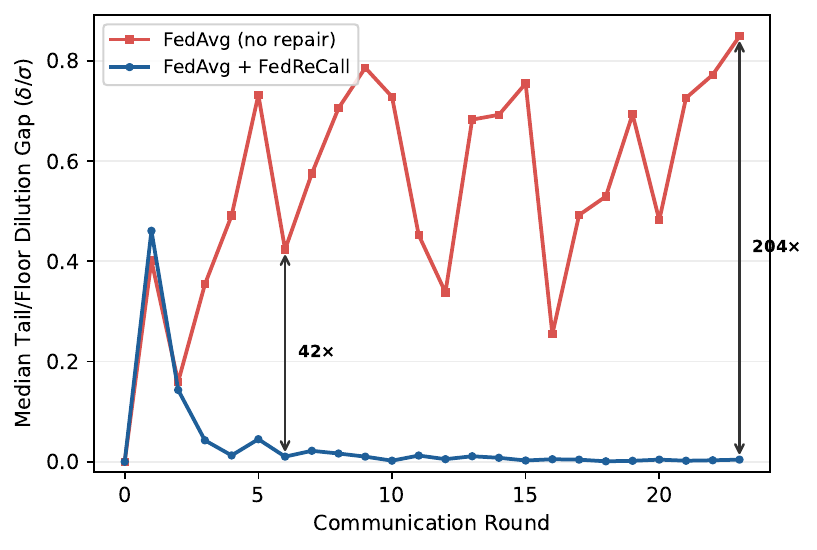}
    \captionof{figure}{\textbf{Fragility repair.} Our method reduces tail/floor dilution.}
    \label{fig:fragility-repair}
  \end{minipage}
  \hfill
  \begin{minipage}[t]{0.60\linewidth}
    \centering
    \includegraphics[width=\linewidth]{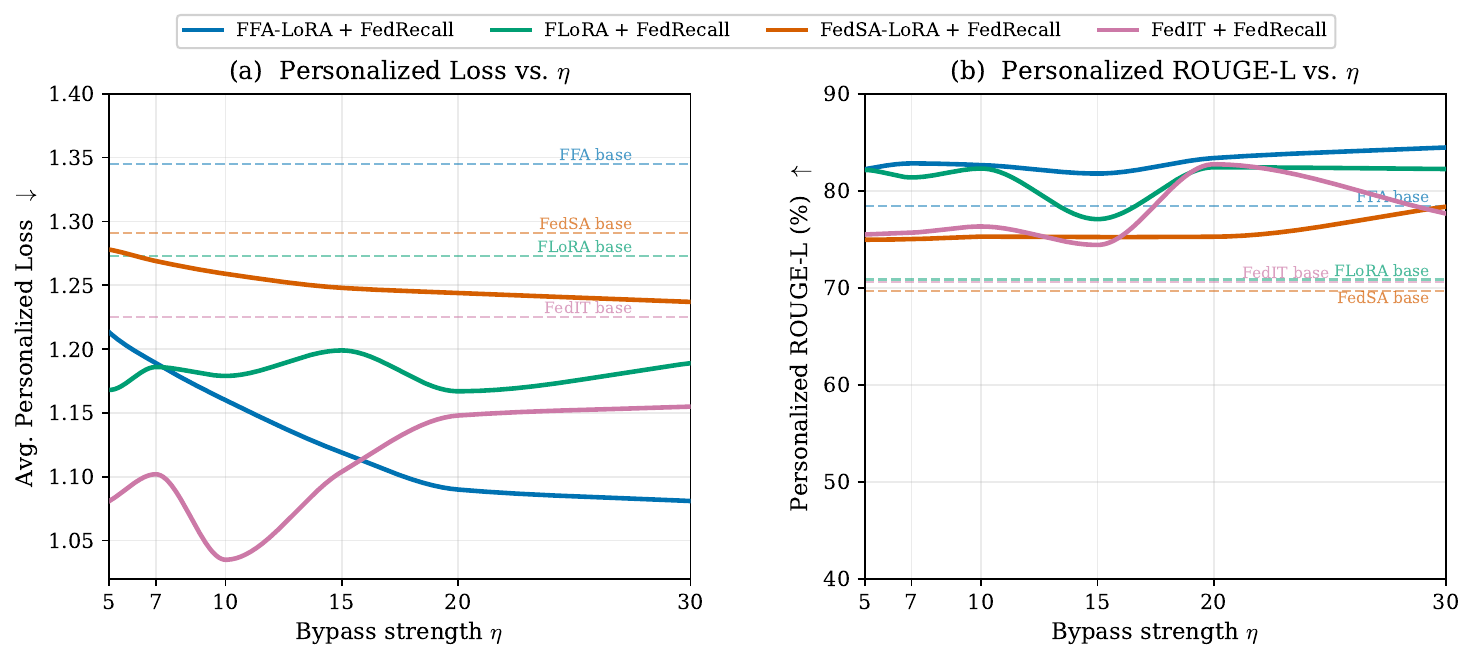}
    \captionof{figure}{\textbf{Bypass strength sensitivity.} The useful $\eta$ range depends on the base aggregator.}
    \label{fig:eta-sensitivity}
  \end{minipage}
\end{figure}

\paragraph{Component ablation and gate validation.}
The frozen bypass and the quality gate play different roles.
The bypass supplies the missing directions during local adaptation, which accounts for most of the personalized improvement.
The gate validates the cached correction as a whole, enabling it only when it lowers loss on the client's probe batch.
This matters because early caches can be stale or over-amplified; without the gate, recall remains helpful for personalization but can degrade the shared model.
Table~\ref{tab:gate} in Appendix~\ref{app:gate} shows that enabling the bypass with gap-weighted tail/floor caches lowered loss on average, and the gate often accepted these caches.
For the tested head/middle caches, enabling the bypass increased loss on average, and the gate rejected all of them.

\paragraph{Training dynamics and fragility repair.}
Figure~\ref{fig:convergence} traces the per-round personalized and global loss across all compared methods.
Baselines without FedReCall show round-to-round oscillations consistent with the recovery--disruption cycle in Section~\ref{sec:dilution}; FedReCall dampens these oscillations and converges to lower loss.
Figure~\ref{fig:fragility-repair} tracks the same relative dilution gap as Figure~\ref{fig:motivation}(a) across rounds with FedReCall enabled.
The gap decreases toward zero, showing reduced directional dilution during training.

\paragraph{Sensitivity and robustness.}
Figure~\ref{fig:eta-sensitivity} sweeps the bypass strength $\eta$. FedReCall remains
effective over a non-trivial range of $\eta$, with the preferred value tracking how
much directional dilution the base aggregator leaves: aggregators with stronger
dilution benefit from stronger recall, while aggregators that already preserve
more private signal peak at moderate $\eta$.
This indicates $\eta$ is a coarse global compensation knob rather than a narrow optimum.
Appendix~\ref{app:robustness-diagnostics} reports additional diagnostics over LoRA rank and client participation rate.
The rank sweep checks whether recall becomes more useful as the adapter exposes more weak local directions, while the participation-rate sweep checks whether the effect persists when more clients are selected per communication round.

\section{Conclusion}
Taken together, our analysis and experiments identify directional dilution
as a structured form of personalization loss in federated LoRA:
under task heterogeneity, locally useful directions that are weakly shared
across clients are insufficiently retained after aggregation.
FedReCall addresses this gap through selective, client-private recall
across rounds.
It estimates observable dilution gaps after aggregation, stores reliable missing directions in a private frozen cache, and recalls them through a gated low-rank bypass during later local adaptation.
Because the cache is neither uploaded nor optimized, FedReCall leaves the server aggregation rule, communication payload, and trainable-parameter set unchanged.

Across representative FedLoRA aggregators, the results show that selectively restoring diluted client-specific directions improves personalized adaptation and also strengthens the global model in the main experiments, while remaining competitive on unseen zero-shot evaluation.
Our evaluation focuses on federated LoRA instruction tuning; broader applicability and formal privacy guarantees for client-specific memory remain open.

\begin{ack}
This work was supported by The Natural Science Basis Research Plan in Shaanxi Province of China under Grant No. 2026JC-QYCX-061.
\end{ack}
\bibliographystyle{plainnat}
\bibliography{refs}

\clearpage
\appendix

\section{Gate behaviour details}\label{app:gate}
Table~\ref{tab:gate} examines gate behavior for corrections constructed from different spectral ranges.
Low-strength corrections reduce loss on average with either gap-based or uniform amplitudes, whereas the tested high/mid-strength corrections increase loss and are rejected.
Here, \emph{Bypassed loss} evaluates the candidate with the bypass enabled, including rejected candidates; it is not the deployed loss after gating.
These results illustrate that spectral selection defines the candidate pool, while the loss-based gate determines whether recall is enabled.
\begin{table}[h]
  \caption{Gate behaviour under direction-strength candidate pools.}\label{tab:gate}
  \centering
  \small
  \setlength{\tabcolsep}{4pt}
  \begin{tabular}{lccc}
  \toprule
    Candidate range & Gate pass rate & No-bypass loss & Bypassed loss \\
  \midrule
  Low-strength range ($q_i \ge 0.6$) & $0.78 \pm 0.19$ & $2.00 \pm 0.04$ & $1.95 \pm 0.04$ \\
  Low-strength range, uniform amplitude & $1.00 \pm 0.00$ & $2.07 \pm 0.10$ & $1.98 \pm 0.07$ \\
  High/mid-strength range ($q_i < 0.6$) & $0.00 \pm 0.00$ & $1.96 \pm 0.11$ & $11.51 \pm 0.33$ \\
  \bottomrule
  \end{tabular}
\end{table}

\section{Robustness diagnostics}\label{app:robustness-diagnostics}

Table~\ref{tab:rank-robustness} reports a LoRA-rank diagnostic using the same federation and client-selection seed.
Results for the default rank ($r=32$) are reported in Table~\ref{tab:main} and are omitted here.
The comparison asks whether directional recall is tied to the default rank or becomes more useful as the adapter exposes more weak local directions.
Table~\ref{tab:participation-sweep} complements the default $10\%$ participation setting by increasing the number of clients selected in each round.
Results for the default $10\%$ participation rate are reported in Table~\ref{tab:main} and are omitted here.
This diagnostic keeps the same 50-client federation and client-selection seed, runs for 15 communication rounds, and compares all runs at round 10.

\begin{table}[h]
  \centering
  \small
  \caption{LoRA-rank robustness diagnostic.}
  \label{tab:rank-robustness}
  \begin{tabular}{clcc}
    \toprule
    Rank & Method
      & \shortstack{Avg Pers.\\Loss $\downarrow$}
      & \shortstack{Pers.\\ROUGE-L $\uparrow$} \\
    \midrule
    \multirow{2}{*}{16}
      & FedIT & 1.146 & 83.96 \\
      & \quad + FedReCall & 1.144 & 83.55 \\
    \midrule
    \multirow{2}{*}{64}
      & FedIT & 1.039 & 76.18 \\
      & \quad + FedReCall & 0.960 & 77.88 \\
    \bottomrule
  \end{tabular}
\end{table}

\begin{table}[h]
  \centering
  \small
  \caption{Participation-rate robustness diagnostic.}
  \label{tab:participation-sweep}
  \begin{tabular}{clcc}
    \toprule
    Part. & Method
      & \shortstack{Avg Pers.\\Loss $\downarrow$}
      & \shortstack{Pers.\\ROUGE-L $\uparrow$} \\
    \midrule
    \multirow{2}{*}{$20\%$}
      & FedIT & 1.39 & 68.61 \\
      & \quad + FedReCall & 1.39 & 70.28 \\
    \midrule
    \multirow{2}{*}{$30\%$}
      & FedIT & 1.401 & 66.32 \\
      & \quad + FedReCall & 1.448 & 67.60 \\
    \bottomrule
  \end{tabular}
\end{table}

\section{Same-round subgroup diagnostic}\label{app:subgroup}

We compare each base method and its FedReCall variant on the same five clients in a selected round.
For each paired client, we compute $\Delta$Loss as base loss minus FedReCall loss and $\Delta$ROUGE-L as FedReCall ROUGE-L minus base ROUGE-L.
We then group the paired clients by data volume and by baseline difficulty.

\begin{table}[h]
  \caption{Same-round paired subgroup diagnostic. Positive $\Delta$Loss means FedReCall lowers client loss. The last two columns count how many data-volume and baseline-difficulty groups have positive mean $\Delta$Loss.}
  \label{tab:subgroup-paired}
  \centering
  \small
  \begin{tabular}{lccccc}
    \toprule
    Base method & Paired clients & $\Delta$Loss $\uparrow$ & $\Delta$ROUGE-L $\uparrow$ & Data-volume groups & Difficulty groups \\
    \midrule
    FedIT      & 5 & 0.2881 & 5.70 & 3/3 & 3/3 \\
    FLoRA      & 5 & 0.0127 & 0.45 & 2/3 & 2/3 \\
    FFA-LoRA   & 5 & 0.2554 & 4.93 & 3/3 & 3/3 \\
    FedSA-LoRA & 5 & 0.1016 & 3.09 & 2/3 & 2/3 \\
    \bottomrule
  \end{tabular}
\end{table}

\section{QR-compressed SVD for cache construction}\label{app:qr-svd}

The cache construction requires the SVD of the effective update $\widetilde{\Delta W}_{c,l}^{t} \in \mathbb{R}^{d_{\mathrm{out}} \times d_{\mathrm{in}}}$ (Eq.~\ref{eq:effective-update}), which can be prohibitively expensive if materialized as a dense matrix.
We exploit the low-rank factored form to avoid this.

When no bypass is active ($m_c^t = 0$), the effective update is $s_l B_{c,l}^t A_{c,l}^t$, which already has rank at most $r$.
When the bypass is active, we have
\[
  \widetilde{\Delta W}_{c,l}^{t}
  = \underbrace{[\,s_l B_{c,l}^t \;\mid\; \lambda_{c,l}^{t} U_{\mathrm{sel}}^{\mathrm{prev}} \mathrm{diag}(\boldsymbol{\delta}^{\mathrm{prev}})\,]}_{L \,\in\, \mathbb{R}^{d_{\mathrm{out}} \times (r + k)}}
  \underbrace{\begin{bmatrix} A_{c,l}^t \\ V_{\mathrm{sel}}^{\mathrm{prev}\top} \end{bmatrix}}_{R \,\in\, \mathbb{R}^{(r+k) \times d_{\mathrm{in}}}},
\]
where $k = |I_{c,l}^{\mathrm{prev}}|$ is the number of cached tail/floor directions (at most $|\mathrm{tail}| + |\mathrm{floor}|$).
The product $L R$ has rank at most $r + k$, and its SVD can be obtained without forming the $d_{\mathrm{out}} \times d_{\mathrm{in}}$ matrix:
\begin{enumerate}
  \item Compute a thin QR factorization $L = Q_L R_L$, where $Q_L \in \mathbb{R}^{d_{\mathrm{out}} \times (r+k)}$ has orthonormal columns and $R_L \in \mathbb{R}^{(r+k) \times (r+k)}$.
  \item Form the small matrix $M = R_L R \in \mathbb{R}^{(r+k) \times d_{\mathrm{in}}}$.
  \item Compute the SVD $M = U_M \Sigma V^\top$.
  \item The left singular vectors of $\widetilde{\Delta W}_{c,l}^{t}$ are $Q_L U_M$; the singular values and right singular vectors are $\Sigma$ and $V$.
\end{enumerate}
All operations involve matrices of size at most $(r+k) \times \max(d_{\mathrm{out}}, d_{\mathrm{in}})$, giving a total cost of $O\bigl((r+k)^2 (d_{\mathrm{out}} + d_{\mathrm{in}})\bigr)$ per layer, compared to $O(d_{\mathrm{out}} d_{\mathrm{in}} \min(d_{\mathrm{out}}, d_{\mathrm{in}}))$ for a dense SVD.

\section{Gradient flow through the frozen bypass}\label{app:gradient-flow}
The frozen bypass contributes a cached correction to the layer output, while the LoRA factors are updated through backpropagation.

The bypassed forward pass for layer $l$ is (Eq.~\ref{eq:bypass})
\[
  y = W_{\mathrm{base}} x + s_l B_l A_l x + \lambda_{c,l} C_{c,l} x.
\]
For a gate-accepted bypass, $C_{c,l}$ and $\lambda_{c,l}$ remain
fixed during local training. The layer differential is
\[
  dy = (W_{\mathrm{base}} + s_l B_l A_l + \lambda_{c,l} C_{c,l})\,dx
       + s_l(dB_l)A_lx + s_lB_l(dA_l)x.
\]
Let $g=\nabla_y\mathcal{L}$ denote the gradient arriving at this layer.
The parameter gradients are
\[
  \nabla_{A_l}\mathcal{L} = s_l B_l^\top g x^\top,
  \qquad
  \nabla_{B_l}\mathcal{L} = s_l g(A_lx)^\top.
\]
These expressions retain the standard LoRA form, with $g$ evaluated
at the bypassed output.
The bypass term $\lambda_{c,l} C_{c,l} x$ affects the loss $\mathcal{L}$ by changing the output $y$, and therefore changes the upstream gradient $\partial \mathcal{L}/\partial y$.

In effect, the frozen bypass shifts the output baseline from which LoRA operates: during local adaptation, the LoRA factors need not spend capacity re-learning the directions already restored by the cache, and can focus on further task-specific adaptation.
No stop-gradient is applied to the shared input $x$, so gradient information flows freely to all layers below.

\section{Bypass strength calibration derivation}\label{app:eta-derivation}

We show that the per-layer scaling $\lambda_{c,l}$ in Eq.~\ref{eq:eta} achieves the target bypass-to-LoRA norm ratio $\eta$ up to negligible $\epsilon$-stabilizer terms.

\paragraph{Setup.}
The cache admits the factorization $C_{c,l} = U_{\mathrm{sel}} \,\mathrm{diag}(\boldsymbol{\delta})\, V_{\mathrm{sel}}^\top$,
where the columns of $U_{\mathrm{sel}}$ and $V_{\mathrm{sel}}$ are subsets of orthonormal singular vectors.
Because distinct direction atoms $\phi_i = u_i v_i^\top$ are Frobenius-orthogonal,
\[
  \|C_{c,l}\|_F^2 = \sum_{i \in I_{c,l}^{t,\mathrm{elig}}} \delta_i^2 = \|\boldsymbol{\delta}\|_2^2.
\]
\paragraph{Derivation.}
Substituting Eq.~\ref{eq:eta} into the bypass norm:
\[
  \|\lambda_{c,l} C_{c,l}\|_F
  = \lambda_{c,l} \|C_{c,l}\|_F
  = \eta \cdot \frac{\|s_l B_l A_l\|_F}{\|C_{c,l}\|_F + \epsilon} \cdot \|C_{c,l}\|_F.
\]
Dividing by $\|s_l B_l A_l\|_F$:
\[
  \frac{\|\lambda_{c,l} C_{c,l}\|_F}{\|s_l B_l A_l\|_F}
  = \eta \cdot \frac{\|C_{c,l}\|_F}{\|C_{c,l}\|_F + \epsilon}.
\]
When $\|C_{c,l}\|_F \gg \epsilon$, the ratio approaches $\eta$.
The $\epsilon$ term safeguards division by zero.
\section{Data preparation and client selection}\label{app:data}

\paragraph{Client pool.}
Following~\citet{bai2024flexlora}, we use Super-Natural Instructions~\cite{wang2022super} to construct a task-heterogeneous federation of 511 clients covering 76 NLP task types.
Each client holds a single task, and within-task training data is subsampled to $10\%$ following the original FlexLoRA protocol.

\paragraph{50-client subset.}
From the 511-client pool we draw 50 clients uniformly at random (\texttt{random.sample(range(511),\,50)}, seed\,=\,42) and re-index them as clients $0, \dots, 49$.
A deterministic mapping from new to original client IDs is stored for reproducibility.
The selected 50 clients span 23 NLP task types; per-client training-set sizes range from 16 to 520 samples (median 127, mean 232).

\paragraph{Per-round participation.}
In each communication round, 5 clients ($10\%$) are sampled without replacement.
The client-selection seed is fixed to 42 and shared across all training seeds $\{42, 43, 44\}$, so that every run uses an identical participation schedule.
This design isolates the reported variance to training randomness alone, excluding participation-schedule noise.

\section{Bypass strength selection}\label{app:eta-sweep}
Table~\ref{tab:eta-sweep} reports a single-seed diagnostic sweep over the bypass-strength parameter $\eta$ (seed~42, $q{=}0.6$, $30$ rounds).
This sweep examines how bypass strength affects personalized performance across different base aggregators.
Since $\eta$ is applied through the norm calibration in Eq.~\ref{eq:eta}, it acts as one coarse global compensation factor across layers and clients.

\begin{table}[h]
\centering
\caption{Average personalized loss of each baseline with FedReCall across $\eta$.}\label{tab:eta-sweep}
\small
\begin{tabular}{lcccccccc}
\toprule
$\eta$ & 2 & 3.5 & 5 & 7 & 10 & 15 & 20 & 30 \\
\midrule
FFA-LoRA    & 1.282 & 1.248 & 1.213 & 1.189 & 1.160 & 1.119 & 1.090 & 1.081 \\
FLoRA       & 1.147 & 1.176 & 1.168 & 1.186 & 1.179 & 1.199 & 1.167 & 1.189 \\
FedSA-LoRA  & 1.285 & 1.282 & 1.278 & 1.269 & 1.259 & 1.248 & 1.244 & 1.237 \\
FedIT      & 1.283 & 1.248 & 1.081 & 1.102 & 1.035 & 1.104 & 1.148 & 1.155 \\
\bottomrule
\end{tabular}
\end{table}

\section{Computational infrastructure}\label{app:infra}
All experiments are conducted on a single NVIDIA GeForce RTX 5090 GPU.
The codebase is built on PyTorch 2.7.0 (CUDA 12.8).

\paragraph{Client-side compute and storage.}
FedReCall does not change the communication payload or the trainable-parameter set, but it does add client-side computation and private state.
The extra computation comes from QR-compressed SVD cache construction and a one-batch quality gate.
The gate reuses a local mini-batch already available on the client; it does not require uploading data or storing a separate gate dataset.
The private cache stores selected triplets $(\delta_i,u_i,v_i)$ and remains local to the client.
Table~\ref{tab:overhead} reports the average per-round wall-clock time measured over the stable training phase (excluding initial warm-up rounds).

\begin{table}[h]
\centering
\caption{Client-side wall-clock overhead of FedReCall. The increment is measured relative to each corresponding base method, not relative to FedIT.}\label{tab:overhead}
\small
\begin{tabular}{lccc}
\toprule
Base method & Base (min) & + FedReCall (min) & Increment \\
\midrule
FedIT      & 3.4 & 4.7 & +1.3 min / +38\% \\
FFA-LoRA   & 4.1 & 4.9 & +0.8 min / +20\% \\
FLoRA      & 5.5 & 6.5 & +1.0 min / +18\% \\
FedSA-LoRA & 4.4 & 4.7 & +0.3 min / +7\% \\
\midrule
\multicolumn{4}{l}{\emph{Dual-LoRA personalized baselines, no FedReCall}} \\
\midrule
FedDPA-T (1$\times$) & \multicolumn{2}{c}{5.1} & -- \\
FedDPA-T (2$\times$) & \multicolumn{2}{c}{6.3} & -- \\
FDLoRA              & \multicolumn{2}{c}{4.8} & -- \\
\bottomrule
\end{tabular}
\end{table}

\section{Does the benefit depend on direction identity?}\label{app:direction-controls}

\subsection*{Does direction identity matter?}

Figure~\ref{fig:direction-interventions} reports paired interventions on frozen models evaluated on held-out data, without gate selection or retraining.
Each point represents one client.
Panels (a) and (c) compare restoration gains and removal harms for selected and matched random directions, respectively.
Panel (b) compares restoration gains for owners and other clients, while panel (d) compares loss under the original and sign-reversed corrections.

\subsection*{Does this functional value translate into practical gains?}

These comparisons test direction choice, client specificity, and sign orientation.
We next examine whether the complete directional correction also provides practical benefits when used through the deployed bypass.
Table~\ref{tab:dolly-training-gains} reports paired personalized-loss results on Dolly-15k-derived data with the 1.3B model.

\begin{table}[htbp]
  \centering
  \small
  \setlength{\tabcolsep}{4pt}
  \renewcommand{\arraystretch}{1.15}
  \caption{Paired training gains on Dolly-15k-derived data (1.3B). Values are averaged over the last three rounds, with matched clients within each baseline/FedReCall pair.}  \label{tab:dolly-training-gains}
  \begin{tabular*}{\linewidth}{@{\extracolsep{\fill}}lrrr@{}}
    \toprule
    Base method  & Baseline loss & + FedReCall loss & Loss reduction \\
    \midrule
    FedIT & 1.878 & \textbf{1.652} & \textbf{12.04\%} \\
    FFA-LoRA  & 1.993 & \textbf{1.622} & \textbf{18.62\%} \\
    \bottomrule
  \end{tabular*}
\end{table}

The earlier eight-round evaluation in Table~\ref{tab:direction-deployment} complements these training results with bypass controls.
At the same model endpoint, enabling the bypass reduces held-out loss in all 30 evaluated events across nine clients, with a mean reduction of 0.0618 (3.08\%).
The client-level and final-three-round comparisons also show improvements in loss and ROUGE-L.
The same-endpoint comparison isolates the immediate contribution of the bypass, while the remaining comparisons summarize performance under the matched training runs.

\begin{table}[htbp]
  \centering
  \small
  \setlength{\tabcolsep}{4pt}
  \caption{Practical benefits of the complete bypass on Dolly-15k-derived data. Positive values indicate improvements; a dash denotes an unreported metric.}
  \label{tab:direction-deployment}
  \renewcommand{\arraystretch}{1.15}
  \begin{tabular*}{\linewidth}{@{\extracolsep{\fill}}lccl@{}}
    \toprule
    Comparison & Loss reduction $\uparrow$ & ROUGE-L gain $\uparrow$ & Consistency \\
    \midrule
    Same-endpoint bypass off/on & \textbf{0.0618} (3.08\%) & -- & 30/30 events; 9/9 clients \\
    Post-cache client mean & \textbf{0.0406} & \textbf{+0.994} & 9/10 loss; 10/10 ROUGE-L \\
    Last-three-round mean & \textbf{0.0667} (3.66\%) & \textbf{+2.23} & Schedule matched \\
    \bottomrule
  \end{tabular*}
\end{table}

Together, the controlled interventions support owner-specific functional information in the tested directions, while the deployment results show that the complete correction can yield practical benefits.
These complementary findings motivate selectively retaining diluted client information as a private bypass.

\section{Factor-wise discrepancy and directional attenuation}
\label{app:aggregation-discrepancy}

For a fixed layer and round, suppress the layer and round indices
and assume a common LoRA scaling $s$.
Let $p_j\geq 0$, $\sum_jp_j=1$,
$\bar A=\sum_jp_jA_j$, and $\bar B=\sum_jp_jB_j$.
The exact and factor-wise aggregate updates are
\begin{equation}
  X_{\mathrm{exact}}=s\sum_jp_jB_jA_j,
  \qquad
  X_{\mathrm{fw}}=s\bar B\bar A.
\end{equation}
Their difference satisfies
\begin{equation}\label{eq:factor-wise-residual}
  R:=X_{\mathrm{exact}}-X_{\mathrm{fw}}
  =s\sum_jp_j(B_j-\bar B)(A_j-\bar A).
\end{equation}
Expanding the centered product gives
$\sum_jp_jB_jA_j-\bar B\bar A$, establishing the identity.

This residual describes the difference between two aggregation
rules, whereas $\delta_i$ in Eq.~\ref{eq:delta} measures a local
direction's retention deficit relative to the actual aggregate.
The projection $\langle R,\phi_i\rangle_F$ can have either sign,
so a nonzero residual does not imply attenuation of every direction.

If either factor is identical across clients, $R=0$.
Nevertheless, exact averaging can still attenuate or cancel
client-specific directions, as illustrated by
Eq.~\ref{eq:private-signal-cancellation}.
Algebraic exactness and client-specific directional retention
are therefore distinct properties.
FedReCall constructs its memory from the observed directional
deficit rather than from $R$ itself.


\newpage
\section*{NeurIPS Paper Checklist}



\begin{enumerate}

\item {\bf Claims}
    \item[] Question: Do the main claims made in the abstract and introduction accurately reflect the paper's contributions and scope?
    \item[] Answer: \answerYes{} 
    \item[] Justification: The abstract and introduction state the main contributions of FedReCall, including the identification of directional dilution in federated LoRA, the client-private dilution-gap compensation mechanism, and the empirical improvements across FedLoRA aggregators. The claims are limited to the federated LoRA fine-tuning setting and are supported by the method analysis and experiments reported in the paper.

\item {\bf Limitations}
    \item[] Question: Does the paper discuss the limitations of the work performed by the authors?
    \item[] Answer: \answerYes{} 
    \item[] Justification: The paper discusses the main limitations in the conclusion.

\item {\bf Theory assumptions and proofs}
    \item[] Question: For each theoretical result, does the paper provide the full set of assumptions and a complete (and correct) proof?
    \item[] Answer: \answerYes{} 
    \item[] Justification: Proposition 1 states explicit assumptions and is proved using Weyl's inequality. The appendices derive the aggregation residual and bypass norm calibration.    \begin{itemize}
        \item The answer \answerNA{} means that the paper does not include theoretical results. 
        \item All the theorems, formulas, and proofs in the paper should be numbered and cross-referenced.
        \item All assumptions should be clearly stated or referenced in the statement of any theorems.
        \item The proofs can either appear in the main paper or the supplemental material, but if they appear in the supplemental material, the authors are encouraged to provide a short proof sketch to provide intuition. 
        \item Inversely, any informal proof provided in the core of the paper should be complemented by formal proofs provided in appendix or supplemental material.
        \item Theorems and Lemmas that the proof relies upon should be properly referenced. 
    \end{itemize}

    \item {\bf Experimental result reproducibility}
    \item[] Question: Does the paper fully disclose all the information needed to reproduce the main experimental results of the paper to the extent that it affects the main claims and/or conclusions of the paper (regardless of whether the code and data are provided or not)?
    \item[] Answer: \answerYes{} 
    \item[] Justification: The paper provides the key information needed to reproduce the main experiments, including the SuperNI-derived task-heterogeneous federation, the 50-client subset, the base model, LoRA rank, client participation rate, training seeds, client-selection seed, evaluation metrics, and FedReCall hyperparameters. Algorithm 1 specifies the full client-side procedure, while the appendix provides details on client selection, bypass-strength sensitivity, and computational infrastructure.
    \begin{itemize}
        \item The answer \answerNA{} means that the paper does not include experiments.
        \item If the paper includes experiments, a \answerNo{} answer to this question will not be perceived well by the reviewers: Making the paper reproducible is important, regardless of whether the code and data are provided or not.
        \item If the contribution is a dataset and\slash or model, the authors should describe the steps taken to make their results reproducible or verifiable. 
        \item Depending on the contribution, reproducibility can be accomplished in various ways. For example, if the contribution is a novel architecture, describing the architecture fully might suffice, or if the contribution is a specific model and empirical evaluation, it may be necessary to either make it possible for others to replicate the model with the same dataset, or provide access to the model. In general. releasing code and data is often one good way to accomplish this, but reproducibility can also be provided via detailed instructions for how to replicate the results, access to a hosted model (e.g., in the case of a large language model), releasing of a model checkpoint, or other means that are appropriate to the research performed.
        \item While NeurIPS does not require releasing code, the conference does require all submissions to provide some reasonable avenue for reproducibility, which may depend on the nature of the contribution. For example
        \begin{enumerate}
            \item If the contribution is primarily a new algorithm, the paper should make it clear how to reproduce that algorithm.
            \item If the contribution is primarily a new model architecture, the paper should describe the architecture clearly and fully.
            \item If the contribution is a new model (e.g., a large language model), then there should either be a way to access this model for reproducing the results or a way to reproduce the model (e.g., with an open-source dataset or instructions for how to construct the dataset).
            \item We recognize that reproducibility may be tricky in some cases, in which case authors are welcome to describe the particular way they provide for reproducibility. In the case of closed-source models, it may be that access to the model is limited in some way (e.g., to registered users), but it should be possible for other researchers to have some path to reproducing or verifying the results.
        \end{enumerate}
    \end{itemize}

\item {\bf Open access to data and code}
    \item[] Question: Does the paper provide open access to the data and code, with sufficient instructions to faithfully reproduce the main experimental results, as described in supplemental material?
    \item[] Answer: \answerYes{} 
    \item[] Justification: The submission includes an anonymized code package with the implementation and reproduction scripts. The experiments use publicly available datasets and pretrained models, and the paper provides the necessary experimental details, including the dataset construction, model configuration, federated protocol, hyperparameters, seeds, and evaluation metrics. The code package and the paper together provide sufficient information to reproduce the main experimental results.    

\item {\bf Experimental setting/details}
    \item[] Question: Does the paper specify all the training and test details (e.g., data splits, hyperparameters, how they were chosen, type of optimizer) necessary to understand the results?
    \item[] Answer: \answerYes{} 
    \item[] Justification:The paper specifies the main training and evaluation settings, including the task-heterogeneous SuperNI client construction, the number of clients, the client participation rate, the base model, LoRA rank, personalized and global evaluation metrics, training seeds, and client-selection seed.

\item {\bf Experiment statistical significance}
    \item[] Question: Does the paper report error bars suitably and correctly defined or other appropriate information about the statistical significance of the experiments?
    \item[] Answer: \answerYes{} 
    \item[] Justification: We report sample standard deviations across three training seeds for the main results (Table 2). Figure 4 presents paired client-level outcomes for the functional controls.
    \begin{itemize}
        \item The answer \answerNA{} means that the paper does not include experiments.
        \item The authors should answer \answerYes{} if the results are accompanied by error bars, confidence intervals, or statistical significance tests, at least for the experiments that support the main claims of the paper.
        \item The factors of variability that the error bars are capturing should be clearly stated (for example, train/test split, initialization, random drawing of some parameter, or overall run with given experimental conditions).
        \item The method for calculating the error bars should be explained (closed form formula, call to a library function, bootstrap, etc.)
        \item The assumptions made should be given (e.g., Normally distributed errors).
        \item It should be clear whether the error bar is the standard deviation or the standard error of the mean.
        \item It is OK to report 1-sigma error bars, but one should state it. The authors should preferably report a 2-sigma error bar than state that they have a 96\% CI, if the hypothesis of Normality of errors is not verified.
        \item For asymmetric distributions, the authors should be careful not to show in tables or figures symmetric error bars that would yield results that are out of range (e.g., negative error rates).
        \item If error bars are reported in tables or plots, the authors should explain in the text how they were calculated and reference the corresponding figures or tables in the text.
    \end{itemize}

\item {\bf Experiments compute resources}
    \item[] Question: For each experiment, does the paper provide sufficient information on the computer resources (type of compute workers, memory, time of execution) needed to reproduce the experiments?
    \item[] Answer: \answerYes{} 
    \item[] Justification: The paper reports the computational infrastructure used for the experiments, including the GPU type and software stack. It also provides per-round wall-clock measurements for each base method and its FedReCall variant, and explicitly separates FedReCall’s added client-side overhead from the base methods.
    
\item {\bf Code of ethics}
    \item[] Question: Does the research conducted in the paper conform, in every respect, with the NeurIPS Code of Ethics \url{https://neurips.cc/public/EthicsGuidelines}?
    \item[] Answer: \answerYes{} 
    \item[] Justification: The research uses existing public datasets and pretrained models, does not collect new personal data, and does not involve human-subject studies. The public release provides the method implementation rather than client-specific cache contents or newly collected sensitive data.

\item {\bf Broader impacts}
    \item[] Question: Does the paper discuss both potential positive societal impacts and negative societal impacts of the work performed?
    \item[] Answer: \answerNo{} 
    \item[] Justification: The paper discusses its technical scope and privacy limitations, but does not explicitly discuss both positive and negative societal impacts.
    
\item {\bf Safeguards}
    \item[] Question: Does the paper describe safeguards that have been put in place for responsible release of data or models that have a high risk for misuse (e.g., pre-trained language models, image generators, or scraped datasets)?
    \item[] Answer: \answerNA{} 
    \item[] Justification: The paper does not release a new pretrained language model, image generator, scraped dataset, or other high-risk asset requiring special release safeguards. The work proposes and evaluates a federated LoRA fine-tuning method using existing models and datasets, and the client-specific cache is kept local rather than released as a public model artifact.

\item {\bf Licenses for existing assets}
    \item[] Question: Are the creators or original owners of assets (e.g., code, data, models), used in the paper, properly credited and are the license and terms of use explicitly mentioned and properly respected?
    \item[] Answer: \answerYes{} 
    \item[] Justification: The paper properly cites the existing datasets, pretrained models, and prior methods used in the experiments, including Super-Natural Instructions, LLaMA/DataJuicer-LLaMA, LoRA, and the FedLoRA/PFL baselines. The implementation will respect the licenses and terms of use of these assets, and the released code package will include the corresponding license and attribution information for all external assets used.

\item {\bf New assets}
    \item[] Question: Are new assets introduced in the paper well documented and is the documentation provided alongside the assets?
    \item[] Answer: \answerNA{} 
    \item[] Justification: The paper does not introduce or release a new dataset, benchmark, pretrained model, or other standalone research asset. The main contribution is an algorithmic method and its experimental analysis.

\item {\bf Crowdsourcing and research with human subjects}
    \item[] Question: For crowdsourcing experiments and research with human subjects, does the paper include the full text of instructions given to participants and screenshots, if applicable, as well as details about compensation (if any)? 
    \item[] Answer: \answerNA{} 
    \item[] Justification: The paper does not involve crowdsourcing, user studies, human-subject experiments, or newly collected human annotations. All experiments are conducted using existing public datasets and automatic evaluation metrics.

\item {\bf Institutional review board (IRB) approvals or equivalent for research with human subjects}
    \item[] Question: Does the paper describe potential risks incurred by study participants, whether such risks were disclosed to the subjects, and whether Institutional Review Board (IRB) approvals (or an equivalent approval/review based on the requirements of your country or institution) were obtained?
    \item[] Answer: \answerNA{} 
    \item[] Justification: The paper does not involve human subjects, crowdsourcing, user studies, or the collection of new personal data. Therefore, IRB approval or an equivalent human-subjects review is not applicable.

\item {\bf Declaration of LLM usage}
    \item[] Question: Does the paper describe the usage of LLMs if it is an important, original, or non-standard component of the core methods in this research? Note that if the LLM is used only for writing, editing, or formatting purposes and does \emph{not} impact the core methodology, scientific rigor, or originality of the research, declaration is not required.
    \item[] Answer: \answerNA{} 
    \item[] Justification: Although the experiments fine-tune a large language model using LoRA, the core method development does not use an LLM as an important, original, or non-standard component of the research methodology. 

\end{enumerate}

\end{document}